\documentclass[10pt,twocolumn,letterpaper]{article}

\usepackage[pagenumbers]{wacv}
\usepackage[accsupp]{axessibility} 

\usepackage[utf8]{inputenc}
\usepackage{amsmath}
\usepackage{amssymb}
\usepackage{booktabs}
\usepackage{pifont}
\usepackage{placeins}

\newcommand{\cmark}{\ding{51}}
\newcommand{\xmark}{\ding{55}}

\definecolor{wacvblue}{rgb}{0.21,0.49,0.74}
\usepackage[pagebackref,breaklinks,colorlinks,allcolors=wacvblue]{hyperref}

\def\wacvPaperID{9}
\def\confName{WACV}
\def\confYear{2027}

\title{HOIster: Subject-conditioned Transferable Embedding Reasoning for Open-Vocabulary HOI Detection}

\author{Lea Zancani \qquad Astrid Sabourin \qquad Bertrand Luvison\\
Universit\'e Paris-Saclay, CEA, List, F-91120, Palaiseau, France\\
{\tt\small \{lea.zancani, astrid.sabourin, bertrand.luvison\}@cea.fr}
}

\begin{document}
\maketitle

\begin{abstract}
Open-vocabulary Human--Object Interaction (OV-HOI) detection localises people and interaction targets while recognising interactions beyond those seen during training. Existing approaches are typically evaluated within one dataset and model complete verb--object couples as atomic classes, limiting compositional and cross-dataset generalisation.
To address these limitations, we introduce \textbf{HOIster}, \textbf{S}ubject-conditioned \textbf{T}ransferable \textbf{E}mbedding \textbf{R}easoning for Open-Vocabulary \textbf{HOI} Detection, a modular person-centric framework that decouples person localisation from interaction reasoning. For each detected person, interaction queries localise targets through class-agnostic masks over DINOv3 features, while verb and object semantics are predicted separately in a CLIP-aligned embedding space and composed only at inference. This factorisation shares semantic knowledge across interactions and supports novel verb--object compositions.
HOIster establishes a new state of the art among open-vocabulary methods on SWIG-HOI, particularly on rare and unseen interactions. Transferred from SWIG-HOI without HOI fine-tuning, it also outperforms previous methods when evaluated on HICO-DET under standard evaluation, CrossHOI-Bench, and V-COCO, demonstrating strong cross-dataset generalisation.
Code is available at \url{https://github.com/CEA-LIST/HOIster}.
\end{abstract}

\section{Introduction}
\label{sec:intro}

\begin{figure}[!t]
    \centering
    \includegraphics[width=\columnwidth]{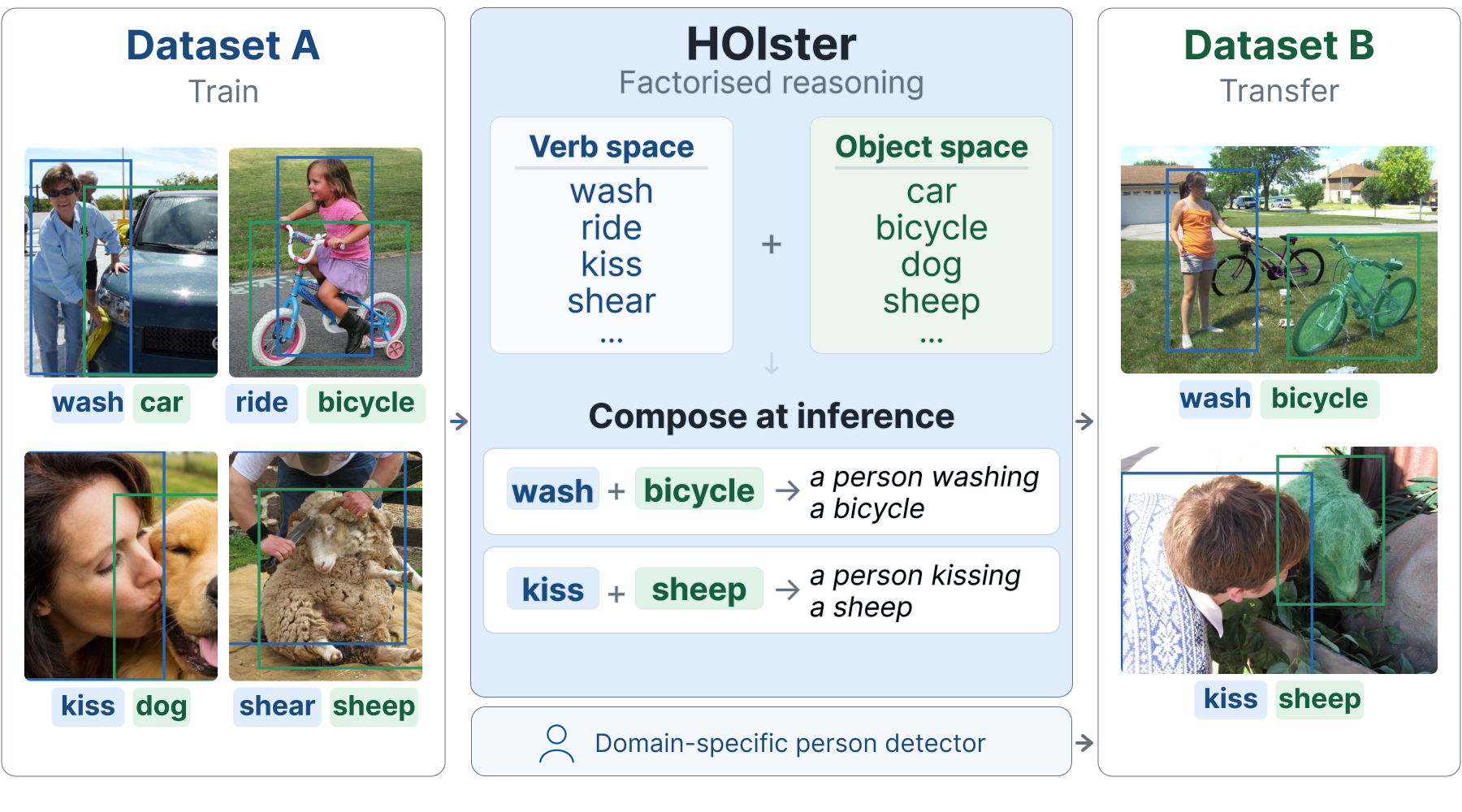}
    \caption{HOIster transfers factorised verb and object concepts across datasets. Domain-specific person detectors remain replaceable, while person-conditioned reasoning discovers interaction targets through class-agnostic masks and recombines the learned concepts into new interactions at inference.}
    \label{fig:teaser}
\end{figure}

Human--Object Interaction (HOI) detection aims to localise people and their interaction targets while recognising the corresponding semantic relationships~\cite{hicodet}.
In an open world, however, recognising a fixed set of HOI classes is not sufficient.
An open-vocabulary HOI detector should generalise both \textit{semantically} to objects and interactions that were rare or absent during training, but also across datasets or shifting domains whose people, scenes, and annotation conventions differ from the source data.

For what concerns \textit{semantic} generalisation, recent vision--language models (VLMs) have made it possible by aligning visual representations with textual class descriptions~\cite{HOICLIP,CLIP4HOI,CMD-SE,MP-HOI,SGCNet,INP-CC}.
However, most open-vocabulary HOI methods still encode interactions as atomic triplets, using prompts such as ``a person \emph{riding} a \emph{horse}.'' Such representations entangle verb and object semantics. Prior work has shown both object-conditioned bias in HOI detectors and a stronger sensitivity of vision--language models to noun changes than to verb changes~\cite{wang2022chairs,yang2024calibrated,momeni2023verbs}. As a result, visually salient object cues may dominate the interaction representation: when observing a person \emph{feeding a horse}, for instance, the model may favour \emph{riding a horse} because the shared object semantics outweigh the subtler visual evidence distinguishing the two actions.
More importantly, although shared representations can implicitly transfer knowledge across interaction classes, modelling complete verb--object combinations as atomic classes provides no explicit mechanism to control or encourage the reuse of verb and object semantics across novel compositions.

A second, less examined limitation concerns person localisation and is particularly relevant for \textit{cross-domain} generalisation.
HOI benchmarks do not provide exhaustive generic person annotations: they label only the people considered relevant under their interaction-centric protocols, and these conventions differ across datasets~\cite{hicodet,swig}. This can lead to missing people, duplicated annotations, or boxes spanning multiple participants, making the supervised notion of a ``person'' dataset-dependent.
When person localisation is trained jointly with HOI recognition, the resulting model can inherit the source dataset's annotation policy, coupling an otherwise transferable interaction representation to a dataset-specific notion of which people should be detected.
To the best of our knowledge, this dataset-dependent person supervision has not previously been studied as a source of limited HOI model portability.
This is undesirable in practical deployment, where adapting a generic person detector is considerably simpler than collecting complete HOI annotations and retraining the full model.

We address these limitations with \textbf{HOIster}, \textbf{S}ubject-conditioned \textbf{T}ransferable \textbf{E}mbedding \textbf{R}easoning for Open-Vocabulary \textbf{HOI} Detection, a modular person-centric framework. HOIster treats the three standard components of an HOI with mechanisms suited to their respective roles. 

First, person localisation is delegated to a replaceable external detector, decoupling it from HOI supervision and allowing the detector to be exchanged or adapted without retraining the interaction model. The same interface can also receive a designated person from a referring-expression or application-specific detector.

Second, person-conditioned interaction queries discover relevant targets through parameter-free soft masks derived from DINOv3 query--patch similarities~\cite{dinov3}. Dense DINOv3 features allow the model to localise the interaction target before assigning it an object category, while the resulting masks pool target-specific features for open-vocabulary recognition. 

Finally, HOIster factorises semantic recognition into separate verb and object predictions, allowing concepts to be shared across interactions and recombined at inference into rare or previously unseen verb--object compositions, and to reduce object bias.

Figure~\ref{fig:teaser} summarizes this transfer setting: verb and object concepts learned separately on a source dataset are recombined into new interactions in a target dataset, while person detection is exchanged independently of the HOI model.

To summarize, our contributions are:
\begin{itemize}
    \item \textbf{Person localisation and portability.}
    We identify dataset-specific person supervision as a barrier to cross-domain HOI portability, and introduce a replaceable person interface that decouples person localisation from interaction reasoning. This enables detector adaptation, as well as subject selection through referring-expression or application-specific detectors, without retraining the HOI model.

    \item \textbf{Class-agnostic target discovery.}
    We propose person-conditioned target localisation through parameter-free masks over frozen DINOv3 features, allowing interaction targets to be detected before their category is known.
    \item \textbf{Factorised interaction reasoning.}
    We predict verb and object semantics separately rather than modelling complete HOI triplets as atomic classes, reducing object bias and allowing semantic knowledge to be shared across interactions and recombined into unseen verb--object compositions.

    \item \textbf{State-of-the-art in-domain and cross-dataset generalisation.}
    HOIster establishes a new state of the art among open-vocabulary methods on the large-vocabulary SWIG-HOI benchmark, with particularly strong results on rare and unseen interactions, and outperforms previous methods when transferred from SWIG-HOI to HICO-DET and V-COCO without HOI fine-tuning.
\end{itemize}

\section{Related Works}
\label{sec:related_work}

\subsection{Human-Object Interaction Detection}
Human-Object Interaction (HOI) detection seeks to localise and categorize the semantic triplets of $\langle \text{human, verb, object} \rangle$ within an image. Traditional methods are generally categorized into two-stage and one-stage frameworks. Two-stage approaches~\cite{pvic, rmlr,drg, sctc, adacm, li2019transferable, viplo, bcom, wu2024exploring} first employ an off-the-shelf detector to generate human and object proposals, subsequently performing interaction recognition.
Although a dedicated detection stage typically yields superior localisation, using a fixed-vocabulary detector inherently constrains the object vocabulary. 
Moreover, relying on features that are not explicitly optimised for relational context can hinder downstream interaction modelling. To alleviate this, various two-stage frameworks incorporate auxiliary cues or architectural modifications, such as leveraging human pose information~\cite{wan2019pose} or reintroducing low-level visual features into the interaction decoder~\cite{bcom, pvic}. In contrast, one-stage methods~\cite{qahoi, muren, ppdm, tu2023agglomerative, zhou2022human} directly predict interaction and human/object boxes. Despite their effectiveness, traditional HOI detection architectures are fundamentally constrained by a fixed vocabulary of interaction categories, which significantly inhibits their generalisation to the diverse and long-tailed interactions of real-world scenarios. Addressing these generalisation gaps has prompted a transition toward zero-shot and open-vocabulary approaches, providing the foundational context for the development of HOIster.

\subsection{Zero-shot and Open-vocabulary HOI detection}
The research trajectory in HOI detection has recently shifted from closed-set scenarios toward zero-shot and open-vocabulary paradigms. Zero-shot methods evaluate the generalisation of interaction concepts by testing on annotated categories that were withheld during training \cite{LAIN, CLIP4HOI, HOICLIP, IR,  hola, unihoi, CMMP, ezhoi, bchoi, bcom, adacm}. These frameworks predominantly consist of two-stage architectures that feature a frozen, pre-trained object detector, and perform interaction classification for seen and unseen categories using a Vision-Language Model (VLM), most notably CLIP~\cite{HOICLIP, adacm, CLIP4HOI, bcom, hola, ezhoi, CMMP, LAIN} or BLIP~\cite{unihoi, bchoi}. Because the initial detection stage relies on a frozen detector typically trained on the 80 COCO categories, evaluation is often restricted to standard partitions of the HICO-DET dataset, thereby precluding evaluation on benchmarks with larger object vocabularies.

In contrast, Open-Vocabulary (OV) methods~\cite{INP-CC, SGCNet, CMD-SE, MP-HOI, slhoi2026} aim to generalise across both novel interactions and novel objects. This is typically achieved by aligning interaction decoder outputs for both the verb and target object simultaneously with CLIP text embeddings. Among them, SL-HOI~\cite{slhoi2026} further demonstrates the value of self-supervised foundation-model features for OV-HOI detection, leveraging DINOv3 for both human--object localisation and open-vocabulary interaction classification.

Despite their flexibility, triplet-level text classifiers remain sensitive to prompt semantics.
Manual templates such as ``a photo of a person [verb] [object]'' mainly rely on category names and may underrepresent the fine-grained human cues needed to distinguish similar interactions.
This can lead to semantic confusion in CLIP-based HOI spaces, especially for interactions involving the same object, such as \textit{hug cat} and \textit{hold cat}~\cite{SGCNet}.
HOICLIP~\cite{HOICLIP} partially addresses this issue by introducing verb-level knowledge, building a verb classifier through visual semantic arithmetic and a lightweight adapter. However, it still relies on human-object pair detection and CLIP embeddings of complete HOI descriptions; verbs are used as an additional cue rather than as part of a fully factorised verb--object formulation.
Other compositional HOI approaches have explored factorised verb–object representations~\cite{shen2018scaling,VCL,FCL}.
Recent open-vocabulary methods further mitigate triplet-level ambiguity with LLM-generated descriptions. SGC-Net~\cite{SGCNet} recursively groups similar classes and generates comparative descriptions, while INP-CC~\cite{INP-CC} uses language-model descriptors to calibrate visually similar HOI concepts and sample hard negatives.
However, these approaches require dataset-specific prompt engineering and LLM-based preprocessing that must be repeated for each new vocabulary, making them difficult to transfer directly and cumbersome to scale to large interaction spaces such as SWIG-HOI~\cite{swig}.
In contrast, HOIster avoids LLM-refined triplet representations by using a person-centric, mask-guided, and factorised formulation.
By decoupling verbs from target objects and grounding interactions around each detected person, our method reduces triplet-level semantic ambiguity while remaining scalable to large-vocabulary OV-HOI detection.


\subsection{Person-centric body cues for behaviour analysis}
Traditional zero-shot HOI detection frameworks often assume that human-object pairs must be localised a priori to recognise their interaction \cite{ezhoi, CMMP, LAIN, bchoi}. However, this neglects the fact that a person's posture, orientation, and spatial context provide significant cues regarding the location of the interaction target. Methods such as \cite{wu2024exploring, zhong2023disentangled} are built on this intuition, but use pose information as explicit additional input rather than letting the network exploit person-centric cues implicitly. This principle is also fundamental to the task of Gaze Following, a specific kind of interaction,  which seeks to identify the specific coordinates of a person's visual attention. A leading approach in that domain, Gaze-LLE~\cite{Gazelle}, employs a frozen scene encoder followed by a gaze decoder conditioned on a "head prompt" to localise the gaze target for a specific individual. 
Inspired by this mechanism, we formulate HOI detection as a person-centric localisation task. We propose that interaction detection and target localisation should be performed simultaneously, driven by the human subject's context. Our architecture adapts the prompting mechanism from Gaze-LLE, replacing the head-specific prompt with a person-box prompt. This allows the decoder to contextualize its analysis to the person of interest and recover the interaction target through spatial attention, as detailed in Sec. \ref{subsec:model_architecture}.

\section{Method}
\label{sec:method}

\subsection{Overview}
\begin{figure*}[!t]
    \centering
    \includegraphics[width=\linewidth]{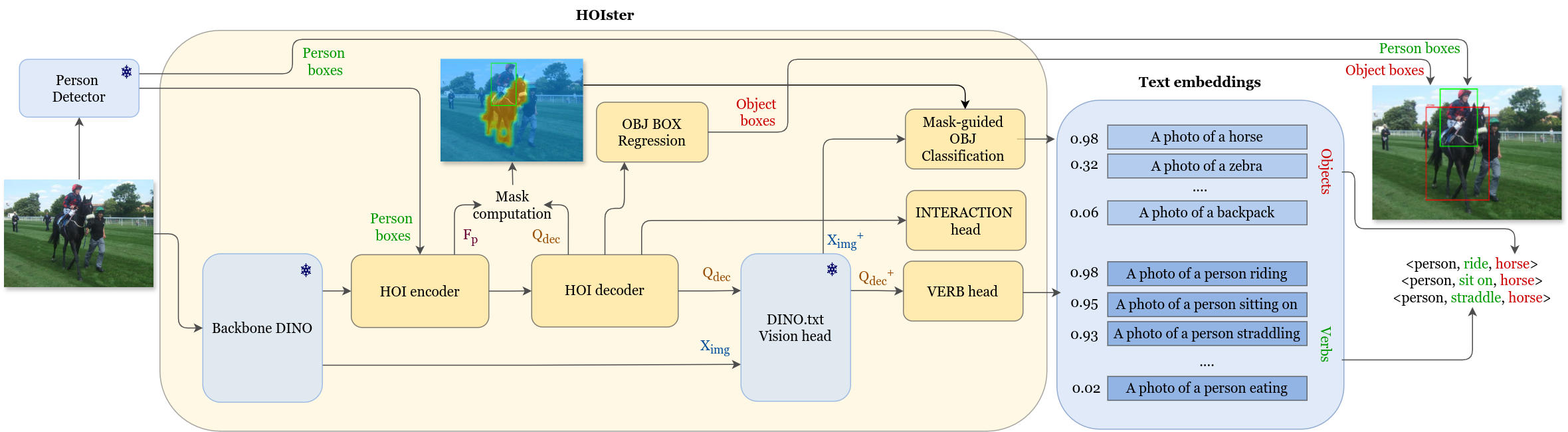}
    \caption{HOIster architecture. A replaceable detector supplies person boxes that condition interaction queries. Query--patch similarities yield class-agnostic masks and boxes, while DINO.txt-aligned verb and object predictions are factorised and composed at inference.}
    \label{fig:overview}
\end{figure*}

HOIster is a modular, person-centric architecture for open-vocabulary Human--Object Interaction (HOI) detection. Given an image and a set of person detections, it predicts for each person a set of interaction targets together with their verb and object semantics. Person localisation is provided by an independent and replaceable detector, interaction targets are discovered in a class-agnostic manner, and verb and object semantics are predicted separately.
As illustrated in Fig.~\ref{fig:overview}, we adopt DINOv3~\cite{dinov3} as the visual backbone because its Gram-anchoring mechanism preserves high-quality, spatially coherent dense features that are well suited to our class-agnostic target masks. For each supplied person box, a HOI encoder produces a person-conditioned scene representation $F_p$. A fixed set of learnable interaction queries attends to $F_p$, yielding person-specific candidates $Q_{\mathrm{dec}}^p$. Each candidate predicts whether it corresponds to a valid interaction and localises its target through query--patch similarity and box regression. The same query is used for verb recognition in the DINO.txt~\cite{dinotxt} embedding space, while its target mask pools object-specific features for object recognition. Localisation and semantic prediction are therefore decoupled, while remaining linked through the same interaction query.
Rather than enumerating all detected human--object pairs or imposing a fixed image-level interaction budget, HOIster allocates a dedicated set of interaction queries to each analysed person. This allows the model to search for interactions for every selected person in the image, instead of forcing all interactions to compete for a single global query set. When computational efficiency or subject-specific analysis is preferred, the same interface can restrict inference to a designated person of interest or to a maximum number of person detections.

\subsection{Replaceable Person Proposals}
\label{subsec:person_provider}

HOIster treats person localisation as an independent input to interaction reasoning. An external detector supplies person boxes and confidence scores through a fixed interface. Consequently, the detector can be exchanged or adapted to a new domain while the interaction model remains unchanged, isolating interaction learning from the person-annotation policy of its training benchmark. The same interface can also receive only a designated person when an application does not require analysing everyone in the image. The detector used in our experiments is specified in Sec.~\ref{subsec: implementation_details}.

\subsection{Person-Conditioned Interaction Queries}
\label{subsec:model_architecture}

Given image features and a person box $b_p$, we embed a spatial map of $b_p$ into the backbone feature map. A Transformer encoder processes the conditioned representation and produces $F_p\in\mathbb{R}^{H_f\times W_f\times d}$. For each person, the HOI Transformer decoder receives $Q$ learnable interaction queries, initialized by combining query embeddings with a global context vector from $F_p$. Cross-attention with $F_p$ produces
$Q_{\mathrm{dec}}^p=\{q_1^p,\ldots,q_Q^p\}$, where each query represents one candidate interaction involving person $p$.

Following DETR-style set prediction~\cite{detr}, Hungarian matching assigns queries to ground-truth interactions. We use an \textit{interaction head} to separate valid candidates from unused queries without introducing a fixed background class into the verb vocabulary. This linear head is trained with standard binary cross-entropy, using target $1$ when a query is matched and $0$ otherwise.

\subsection{Mask-Guided Class-Agnostic Target Discovery}
\label{subsec:target_discovery}

HOIster discovers the target of each interaction before assigning it an object category. 
Instead of relying only on learned box regression, person-conditioned queries are matched directly against DINOv3 dense features, whose spatially coherent representations preserve object structure even without category supervision~\cite{dinov3}. Each query therefore induces a class-agnostic target mask that identifies the relevant region independently of its semantic label.
The mask is then used both for localisation supervision and to pool target-specific features for open-vocabulary object recognition.

\paragraph{Similarity masks.}
The target mask is constructed without an additional mask head: cosine similarity between each normalized decoded query and the normalized spatial DINOv3 features yields a logit map $S$, which we upsample to $64\times64$. 
The mask loss is defined as $\mathcal{L}_{\mathrm{mask}}=\mathcal{L}_{\mathrm{bce}}+\mathcal{L}_{\mathrm{rec}}+\mathcal{L}_{\mathrm{excl}}$, combining pixel-wise binary cross-entropy with recall and exclusion terms.
\begin{align}
\mathcal{L}_{\mathrm{rec}} &= 1-\frac{\|\sigma(S)\odot M_{\mathrm{gt}}\|_1}{\|M_{\mathrm{gt}}\|_1},
\label{eq:mask-recall}\\
\mathcal{L}_{\mathrm{excl}} &= \frac{\|\sigma(S)\odot M_{\mathrm{forb}}\|_1}{\|M_{\mathrm{forb}}\|_1}.
\label{eq:mask-exclusion}
\end{align}
Here, $\sigma$ is the sigmoid, $\odot$ denotes element-wise multiplication, and $\|\cdot\|_1$ sums over pixels. The binary mask $M_{\mathrm{gt}}$ identifies the target, while $M_{\mathrm{forb}}$ is the union of all other instance masks. Thus, recall encourages target coverage, while exclusion suppresses competing regions. The comparison with Dice supervision is provided in Appendix ~A.1.2.

\paragraph{Target boxes and localisation confidence.}
Each interaction query also passes through a lightweight MLP that regresses a normalized target box. 
The trained box head and target mask serve complementary roles: the former directly predicts precise target coordinates compatible with HOI benchmarks without requiring mask post-processing, while the latter isolates the target for classification, reducing feature contamination from nearby instances within the box.
For a matched query, the regression objective combines an $\ell_1$ loss with a generalized IoU loss:
\begin{equation}
\mathcal{L}_{\mathrm{box}}
=
\lambda_{\ell_1}\left\|\hat{b}-b\right\|_1
+
\mathcal{L}_{\mathrm{GIoU}}(\hat{b},b),
\label{eq:box-loss}
\end{equation}
where $\hat b$ and $b$ are the predicted and ground-truth target boxes. A parallel branch predicts a box-confidence logit $c_j^{\mathrm{obj}}$. Rather than treating every matched box as equally reliable, we supervise its confidence with its detached localisation quality:
\begin{equation}
t_j^{\mathrm{obj}}
=
\begin{cases}
\mathrm{IoU}\!\left(\hat b_j^{\mathrm{obj}},
b_{\pi(j)}^{\mathrm{obj}}\right), & j\text{ matched},\\
0, & j\text{ unmatched},
\end{cases}
\label{eq:iou-conf-target}
\end{equation}
where $\pi(j)$ denotes the target assigned to query $j$. A weighted BCE loss $\mathcal L_{\mathrm{objconf}}$ calibrates the confidence to this target while down-weighting unmatched queries. The resulting target-box objective is $\mathcal L_{\mathrm{objbox}}=\mathcal L_{\mathrm{box}}+\mathcal L_{\mathrm{objconf}}$.

\subsection{Factorised Verb--Object Recognition}
\label{subsec:factorized_recognition}
Atomic HOI classification treats each valid verb--object combination as a semantic class, using descriptions such as ``a person [verb] [object].'' HOIster predicts verb and object semantics separately to reduce dataset-specific biases and improve generalisation to rare or unseen interactions.
We adopt SL-HOI's Semantic Bootstrapping~\cite{slhoi2026}, projecting $Q_{\mathrm{dec}}$ into DINO.txt's visual space and passing them through its frozen visual head alongside image tokens to obtain text-aligned queries $Q_{\mathrm{dec}}^+$. HOIster combines this enrichment with person-conditioned interaction queries, class-agnostic mask-guided target discovery, and separate verb and object predictions.

\paragraph{Verb recognition.}
A linear layer followed by Layer Normalization projects each enriched query into the DINO.txt text space. Verb logits are cosine similarities with precomputed verb text embeddings, enabling the vocabulary to be changed without learning a new closed-set classifier. Given the sparse positives and large vocabulary, we combine binary cross-entropy with hard-negative mining:
\begin{equation}
\mathcal{L}_{\mathrm{verb}}
=
\frac{1}{N}\sum_{i=1}^{N}
\frac{1}{|\mathcal S_i|}
\sum_{v\in\mathcal S_i}
\ell_{\mathrm{bce}}(s_{i,v},y_{i,v}),
\label{eq:verb-loss}
\end{equation}
Here, $s_{i,v}$ and $y_{i,v}$ are respectively the predicted logit and binary target for verb $v$ of matched query $i$, and $N$ is the number of matched queries. The set $\mathcal S_i=\mathcal V_i^+\cup\mathcal V_i^{\mathrm{hard}}$ contains every positive verb and the $k$ negative verbs with the highest predicted logits.

\paragraph{Target semantics.}
Object recognition operates on the region discovered by the interaction query rather than on a preclassified object proposal. We resize and normalize its target mask, then pool the post-head DINO.txt patch tokens $X_{\mathrm{img}}^+$:
\begin{equation}
o_i
=
\sum_{u,v}\bar S_i(u,v)X_{\mathrm{img}}^+(u,v),
\label{eq:obj-mask-pooling}
\end{equation}
where $(u,v)$ indexes a spatial location, $\bar S_i(u,v)$ is the normalized mask weight at that location, and $X_{\mathrm{img}}^+(u,v)$ is the corresponding post-head image token. The pooled feature $o_i$ represents the selected target. When training on the source SWIG-HOI vocabulary, a lightweight projection head maps $o_i$ into the DINO.txt text space before computing cosine similarities with object text embeddings; it is trained on matched queries with standard cross-entropy classification. For cross-dataset transfer, we bypass this source-specific projection and directly compare the pooled DINO.txt feature $o_i$ with the object text embeddings of the target vocabulary. This strategy allows to change the object vocabulary without retraining HOIster's semantic heads.

\subsection{Matching and Training Objective}
\label{subsec:training}

For each person, Hungarian matching assigns interaction queries to ground-truth interactions using verb, mask, object-semantic, and target-box detection and confidence costs.
The complete HOI objective combines semantic recognition, interactionness, class-agnostic target localisation, and target-box prediction:
\begin{equation}
\begin{aligned}
\mathcal{L}_{\mathrm{total}}
={}&\mathcal{L}_{\mathrm{verb}}
+\mathcal{L}_{\mathrm{inter}}
+\mathcal{L}_{\mathrm{mask}}\\
&+\mathcal{L}_{\mathrm{objbox}}
+\lambda_{\mathrm{obj}}\mathcal{L}_{\mathrm{obj}}.
\end{aligned}
\label{eq:total-loss}
\end{equation}
The person provider remains frozen throughout this training stage.

\subsection{Inference}
\label{subsec:inference}

At inference, the person detector returns candidate boxes and confidence scores. Any subset of these people can be passed to HOIster; each selected person produces $Q$ interaction queries with a verb distribution, interactionness score, target mask and box, box confidence, and object-class scores. 
Verb and object predictions are combined only at inference to form the final HOI hypotheses, without requiring an atomic classifier over complete interaction triplets.
The confidence of a candidate HOI combines its semantic, interaction, localisation, and person scores:
\begin{equation}
S_{\mathrm{HOI}}
=
S_{\mathrm{verb}}
\cdot S_{\mathrm{inter}}
\cdot S_{\mathrm{obj}}
\cdot S_{\mathrm{box}}
\cdot S_{\mathrm{person}}.
\label{eq:inference-score}
\end{equation}
Here, $S_{\mathrm{verb}}$ and $S_{\mathrm{inter}}$ use sigmoid activations, $S_{\mathrm{obj}}$ comes from the target-semantic module, $S_{\mathrm{box}}$ is the predicted confidence of the regressed target box, and $S_{\mathrm{person}}$ is supplied by the person detector.

\section{Experiments}
\label{sec:experiments}

\begin{table}[b]
    \centering
    \caption{SWIG-HOI comparison: all models are trained and tested on SWIG-HOI. ``Obj. det.'' models use a pre-trained detector with fixed object vocabulary. Methods with $^\ast$ use DINOv3-L/16 as backbone; the other open-vocabulary methods use CLIP-B/16.}
    \label{tab:swig-sota}
    \small
    \setlength{\tabcolsep}{3pt}
    \begin{tabular}{lccccc}
        \toprule
        Method & Obj. det. & Non-rare & Rare & Unseen & Full \\
        \midrule
        \multicolumn{6}{l}{\textit{With object detection pre-training}} \\
        QPIC~\cite{qpic}         & \cmark & 16.95 & 10.84 &  6.21 & 11.12 \\
        GEN-VLKT~\cite{Gen-vlkt}& \cmark & 20.91 & 10.41 & --    & 10.87 \\
        MP-HOI-S~\cite{MP-HOI}  & \cmark & 20.28 & 14.78 & --    & 12.61 \\
        MP-HOI-L~\cite{MP-HOI}  & \cmark & 25.76 & 18.59 & --    & 16.21 \\
        \midrule
        \multicolumn{6}{l}{\textit{Open-vocabulary methods}} \\
        THID~\cite{THID}         & \xmark & 17.67 & 12.82 & 10.04 & 13.26 \\
        CMD-SE~\cite{CMD-SE}     & \xmark & 21.46 & 14.64 & 10.70 & 15.26 \\
        INP-CC~\cite{INP-CC}     & \xmark & 22.84 & 16.74 & 11.02 & 16.74 \\
        SGC-Net~\cite{SGCNet}    & \xmark & 23.67 & 16.55 & 12.46 & 17.20 \\
        SL-HOI$^\ast$~\cite{slhoi2026}  & \xmark & \textbf{30.62} & \underline{24.69} & \underline{19.04} & \underline{24.67} \\
        \textbf{HOIster (Ours)}$^\ast$  & \xmark & \underline{29.02} & \textbf{26.35} & \textbf{22.05} & \textbf{25.90} \\
        \bottomrule
    \end{tabular}
\end{table}

\begin{table*}[!t]
    \centering
    \caption{SWIG-HOI interaction transfer without HOI fine-tuning. HOIster uses a HICO-DET-adapted person detector on HICO-DET and a COCO-pretrained detector on V-COCO.  HICO-DET seen/unseen are defined by verb supervision in SWIG-HOI. CrossHOI uses Setting~1 and top-5 predictions.}
    \label{tab:swig-to-hico}
    \small
    \setlength{\tabcolsep}{2.5pt}
    \begin{tabular}{lccc|cc|ccc}
        \toprule
        & \multicolumn{3}{c|}{HICO-DET mAP} & \multicolumn{2}{c|}{CrossHOI (HICO-DET)} & \multicolumn{3}{c}{V-COCO} \\
        \cmidrule(lr){2-4}\cmidrule(lr){5-6}\cmidrule(lr){7-9}
        Method & Full & SWIG-seen & SWIG-unseen & Macro-F1 & Inst.-F1 & Agent AP & AP S1 & AP S2 \\
        \midrule
        CMD-SE~\cite{CMD-SE}    & 7.73 & 10.09 & 6.78 & 24.97 & 20.62 & 25.00 & 3.66 & 6.28 \\
        INP-CC~\cite{INP-CC}    & 9.39 & 11.98 & 8.69 & 29.14 & 25.16 & -- & -- & -- \\
        SL-HOI~\cite{slhoi2026} & \underline{18.59} & \underline{24.45} & \underline{15.86} & \underline{39.21} & \underline{32.07} & \underline{37.49} & \underline{13.28} & \underline{18.18} \\
        \textbf{HOIster (Ours)} & \textbf{20.52} & \textbf{25.47} & \textbf{19.98} & \textbf{40.01} & \textbf{35.79} & \textbf{48.94} & \textbf{17.21} & \textbf{20.82} \\
        \bottomrule
    \end{tabular}
\end{table*}

\begin{table*}[!t]
\centering
\caption{Architectural decomposition on SWIG-HOI.}
\label{tab:architecture-ablation}
\small
\setlength{\tabcolsep}{4pt}
\begin{tabular}{lccc|cccc}
\toprule
Model & Factorisation & Person conditioning & Mask & Non-rare & Rare & Unseen & Full \\
\midrule
DINO baseline                         & \xmark & \xmark & \xmark & 27.42 & 21.95 & 12.39 & 20.84 \\
HOIster w/o factorisation             & \xmark & \cmark & \cmark & 27.15 & 21.85 & 11.71 & 20.56 \\
HOIster w/o masks                     & \cmark & \cmark & \xmark & 26.75 & 24.10 & 18.65 & 23.35 \\
HOIster w/o person conditioning       & \cmark & \xmark & \cmark & 27.96 & 25.90 & 20.55 & 25.04 \\
\textbf{HOIster}                      & \cmark & \cmark & \cmark & \textbf{29.02} & \textbf{26.35} & \textbf{22.05} & \textbf{25.90} \\
\bottomrule
\end{tabular}
\end{table*}

\subsection{Experimental Setting}

\textbf{Datasets and Evaluation Metrics.}
We evaluate on SWIG-HOI~\cite{swig}, HICO-DET~\cite{hicodet}, and V-COCO~\cite{gupta2015visual}. We use SWIG-HOI as our primary training and in-domain evaluation benchmark. With over 400 actions and 1,000 objects, it provides the largest vocabulary among the considered HOI datasets and a particularly challenging setting for evaluating generalisation to rare and unseen interactions, independently of the replaceable person detector. Its broad semantic coverage also makes it a strong source dataset for evaluating transfer to other HOI benchmarks. HICO-DET, comprising 600 interactions from 117 verbs and 80 objects, is our primary cross-dataset target, while V-COCO provides a complementary transfer setting based on semantic roles and a different interaction annotation space.

Our primary metric is mean Average Precision (mAP). A triplet is correct when both boxes have $\operatorname{IoU}\geq0.5$ with their ground truth and the verb prediction is correct. On SWIG-HOI, we report mAP for non-rare, rare, unseen, and all interactions. To evaluate cross-dataset generalisation, the same SWIG-trained model is tested without HOI fine-tuning on HICO-DET and V-COCO. For HICO-DET, we additionally separate interactions according to whether their verb semantics were observed during SWIG-HOI training. On V-COCO, agent AP evaluates action recognition for each person, while role AP evaluates complete person--action--role predictions under the two official scenarios.

We further evaluate with CrossHOI-Bench~\cite{crosshoi2026}, which provides a complementary assessment of interaction recognition beyond conventional mAP. We adopt Setting~1, the common protocol applicable to HOI-specific models on HICO-DET, and report Macro-F1 across interaction classes and Instance-F1 across evaluation questions. CrossHOI constructs alternatives that share the same object category while differing in the interaction, reducing the extent to which object identity alone can determine the prediction. This is particularly relevant to HOIster, since prior work has documented object-conditioned bias in HOI detectors and vision--language representations~\cite{wang2022chairs,yang2024calibrated}, while our verb--object factorisation is specifically designed to reduce this dependence on object semantics. CrossHOI therefore provides a targeted evaluation of whether this factorised representation better preserves interaction discrimination under cross-dataset transfer.

\subsection{Implementation Details}
\label{subsec: implementation_details}

We use DINOv3~\cite{dinov3} as our visual backbone to extract rich, dense feature maps. We specifically select the DINOv3-L variant as it provides pre-trained weights for the text-aligned heads, which are essential for our open-vocabulary objectives. 
As the external person provider, we use DEIMv2-S~\cite{huang2025deimv2}, chosen because its detector also builds on DINOv3-derived visual features.
Person detection remains independent of HOIster and is adapted separately from HOI training. To account for dataset-specific person-annotation conventions, we fine-tune DEIMv2-S on SWIG-HOI and HICO-DET, while using the original MS-COCO-pretrained detector unchanged for V-COCO. We ablate the detector's impact in Sec.~\ref{subsec:detector-portability}; qualitative examples of person-annotation discrepancies in HOI benchmarks are provided in Appendix ~A.2.2.
We precompute target masks from ground-truth object boxes using SAM2~\cite{sam2}; further details are provided in Appendix ~A.1.1.
The model is optimised using Adam with a learning rate of $1 \times 10^{-3}$ and trained on SWIG-HOI for 100 epochs. We employ a cosine annealing scheduler that decays the learning rate from its initial value to a minimum of $1 \times 10^{-7}$. For the verb loss, we use $k=100$ negative samples.
We set $\lambda_{\ell_1}=5$ and $\lambda_{\mathrm{obj}}=0.1$; all other loss terms have unit weight. Matched interaction and box-confidence queries have unit weight, whereas unmatched queries are down-weighted by $w=0.1$ for both losses.
For cross-dataset evaluation, where the domain shift makes detections more imprecise, we intersect the predicted mask and regressed object box.

\subsection{Comparison with State-of-the-art Methods}

We first evaluate standard in-domain HOI detection on SWIG-HOI (Tab.~\ref{tab:swig-sota}). With over 13K interaction categories, SWIG-HOI provides a substantially larger interaction vocabulary than commonly used HOI benchmarks, making it particularly challenging for rare and unseen interaction recognition. Conversely, in-domain training on HICO-DET can more readily memorise its limited set of compatible verb--object combinations, as further shown in Appendix ~A.3. This setting does not exploit HOIster's ability to replace or adapt the person detector across datasets, instead evaluating the interaction model itself under the standard in-domain protocol. HOIster establishes a new state of the art among open-vocabulary methods with 25.90 full mAP. While SL-HOI remains stronger on non-rare interactions, HOIster performs better on both rare and unseen interactions, with the largest gain on unseen interactions (+3.01 mAP). This is consistent with our factorised formulation being particularly beneficial when complete verb--object compositions are scarce or absent.

We next transfer SWIG-trained interaction models to HICO-DET and V-COCO without HOI fine-tuning (Tab.~\ref{tab:swig-to-hico}), using available, compatible code and checkpoints for baselines. HOIster's modular person detector accommodates target annotation conventions independently of interaction transfer (Sec.~\ref{subsec: implementation_details}), allowing HICO-DET evaluation using an adapted person detector. With this adaptation, HOIster achieves the highest reported scores and reaches 19.98 mAP on the challenging SWIG-unseen HICO-DET interactions versus SL-HOI's 15.86. This supports interaction transfer while showing the benefit of detector adaptation.
CrossHOI-Bench further tests interaction discrimination while limiting object identity as a shortcut; HOIster improves particularly on Instance-F1, from 32.07 to 35.79. 
On V-COCO, HOIster also outperforms the available baselines for both action recognition and complete role prediction, with a particularly large improvement in agent AP, further supporting the benefit of learning verbs and objects separately. 
Together, these results show that HOIster's performance extends beyond its SWIG-HOI training domain and transfers effectively across datasets with different interaction vocabularies and annotation protocols.

\begin{table}[!b]
\centering
\caption{Pairwise person-box agreement at confidence and matching IoU $\geq0.5$. Median IoU uses matched pairs.}
\label{tab:person-box-statistics}
\small
\setlength{\tabcolsep}{3pt}
\begin{tabular}{lccc}
\toprule
Comparison & Matched $A/B$ & F1 & Med. IoU \\
\midrule
\multicolumn{4}{l}{\textbf{SWIG-HOI}} \\
Ann. $\leftrightarrow$ YOLO & 77.4/46.6 & 58.2 & 0.961 \\
Ann. $\leftrightarrow$ RT-DETR & 78.0/43.0 & 55.4 & 0.955 \\
YOLO $\leftrightarrow$ RT-DETR & \textbf{93.0/85.0} & \textbf{88.8} & \textbf{0.967} \\
\midrule
\multicolumn{4}{l}{\textbf{HICO-DET}} \\
Ann. $\leftrightarrow$ YOLO & 45.4/56.2 & 50.2 & 0.912 \\
Ann. $\leftrightarrow$ RT-DETR & 47.5/49.8 & 48.6 & 0.899 \\
YOLO $\leftrightarrow$ RT-DETR & \textbf{95.4/80.8} & \textbf{87.5} & \textbf{0.962} \\
\bottomrule
\end{tabular}
\end{table}

\begin{table*}[!t]
\centering
\caption{Person-detector portability with fixed SWIG-trained HOIster. Seen/unseen follow the SWIG-HOI vocabulary.}
\label{tab:detector-portability}
\small
\setlength{\tabcolsep}{3pt}
\begin{tabular}{lcccc|ccc|cc|ccc}
\toprule
& \multicolumn{4}{c|}{SWIG-HOI mAP} & \multicolumn{3}{c|}{HICO-DET mAP} & \multicolumn{2}{c|}{CrossHOI} & \multicolumn{3}{c}{V-COCO} \\
\cmidrule(lr){2-5}\cmidrule(lr){6-8}\cmidrule(lr){9-10}\cmidrule(lr){11-13}
Person-detector training & Non-rare & Rare & Unseen & Full & Full & Seen & Unseen & Macro-F1 & Inst.-F1 & Agent AP & AP S1 & AP S2 \\
\midrule
COCO only & 24.96 & 23.23 & 19.67 & 22.74 & 18.31 & 22.64 & 17.96 & 37.94 & 33.62 & \textbf{48.94} & 17.21 & \textbf{20.82} \\
SWIG-HOI  & \textbf{29.02} & \textbf{26.35} & \textbf{22.05} & \textbf{25.90} & 18.74 & 23.10 & 18.65 & 38.16 & 32.38 & 41.75 & \textbf{17.40} & 20.25 \\
HICO-DET  & -- & -- & -- & -- & \textbf{20.52} & \textbf{25.47} & \textbf{19.98} & \textbf{40.01} & \textbf{35.79} & -- & -- & -- \\
\bottomrule
\end{tabular}
\end{table*}

\begin{table}[!t]
\centering
\caption{Mask-supervision ablation on SWIG-HOI. Factorisation and person conditioning are fixed across all rows.}
\label{tab:mask-ablation}
\small
\setlength{\tabcolsep}{3pt}
\begin{tabular}{lcccc}
\toprule
Mask supervision & Non-rare & Rare & Unseen & Full \\
\midrule
None                       & 26.75 & 24.10 & 18.65 & 23.35 \\
Dice                       & 28.33 & 25.72 & 20.09 & 24.92 \\
\textbf{Recall--exclusion} & \textbf{29.02} & \textbf{26.35} & \textbf{22.05} & \textbf{25.90} \\
\bottomrule
\end{tabular}
\end{table}

\subsection{Ablation Studies}
\label{subsec: ablations}

\subsubsection{Architectural decomposition.}
We ablate each of the architectural contributions: factorised verb--object recognition, person conditioning, and class-agnostic mask grounding (Tab.~\ref{tab:architecture-ablation}). Removing either person conditioning or masks reduces performance, with the largest drops on unseen interactions. Without person conditioning, unseen mAP falls from 22.05 to 20.55; without masks, it drops further to 18.65. Table~\ref{tab:mask-ablation} confirms the contribution of mask supervision: using standard \textit{Dice} loss instead of the proposed \textit{Recall--exclusion} loss improves over no masks, while our loss performs best, suggesting that explicitly suppressing competing regions provides a stronger spatial signal.
Factorisation has the largest impact. The DINO baseline and HOIster without factorisation obtain comparable full mAP, despite the latter including person conditioning and masks. With factorised recognition, HOIster reaches 25.90 full and 22.05 unseen mAP, compared with 11.71 unseen without factorisation. This highlights factorisation as the central component of the design, with person conditioning and masks providing complementary gains.

\subsubsection{Portability of the person detector.}
\label{subsec:detector-portability}
We test person-detector portability by fixing the SWIG-trained HOIster weights and varying only the external detector (Tab.~\ref{tab:detector-portability}). 
The resulting performance differences confirm that person localisation is dataset-dependent: HOI benchmarks follow different annotation conventions, and the choice of person detector consequently affects downstream HOI predictions.
On SWIG-HOI, the SWIG-adapted detector performs best across all splits.
On HICO-DET, adapting the person detector to HOI data improves over the generic COCO-trained detector, with the HICO-DET-trained detector achieving the best conventional and CrossHOI results.
On V-COCO, the generic COCO detector instead provides the best agent AP and competitive role prediction. 
This illustrates the practical advantage of decoupling person localisation from interaction reasoning: HOIster can use a generic pretrained person detector when its detections are well aligned with the target benchmark, or a dataset-adapted one when the person-annotation conventions differ, without retraining the HOI model.

\FloatBarrier

\subsection{Person Annotation Mismatch}

Central to our proposed method is the observation that HOI benchmarks use interaction-centric annotation protocols, which can lead to dataset-specific definitions of which people are annotated. 
We verify and quantify this issue by comparing benchmark annotations with YOLO and RT-DETR, two widely used object detectors pretrained on MS-COCO, and compare the detectors with each other.
Table~\ref{tab:person-box-statistics} reports one-to-one matches at $\operatorname{IoU}\geq0.5$ and confidence $\geq0.5$. 
HICO-DET is known to contain duplicated boxes for the same  instance~\cite{zhu2024towards}; we further analyse this issue in Appendix~A.2.2.
``Matched A/B'' gives the fraction of boxes in each set matched to the other. For example, in the first row, 77.4\% of SWIG-HOI annotations are matched by YOLO, but only 46.6\% of YOLO detections match a SWIG-HOI annotation.
The detectors agree strongly with each other (87.5--88.8 F1), but substantially less with HOI annotations (48.6--58.2 F1). As matched boxes retain high median IoU, the discrepancy mainly concerns which people are annotated rather than box localisation.
Appendix ~A.2.2 contains examples of annotation differences.
This supports decoupling person localisation from HOI reasoning.



\section{Conclusion}
We introduced HOIster, a modular person-centric framework for open-vocabulary HOI detection. 
HOIster decouples person localisation from interaction reasoning through a replaceable person interface, discovers targets with class-agnostic masks over dense DINOv3 features, and factorises verb and object recognition.
This reduces reliance on complete triplet representations and dataset-specific person localisation while enabling knowledge sharing across interactions.
Experiments on SWIG-HOI show state-of-the-art performance among open-vocabulary methods, with particularly strong gains on rare and unseen interactions.
The same SWIG-trained interaction model also transfers to HICO-DET and V-COCO without HOI fine-tuning, outperforming prior methods on standard cross-dataset evaluation and CrossHOI-Bench.

\section{Acknowledgments}
This project was made possible by the use of the FactoryIA supercomputer, financially supported by the Ile-De-France Regional Council.

{
    \small
    \bibliographystyle{ieeenat_fullname}
    \bibliography{main}
}

\clearpage
\maketitlesupplementary
\setcounter{equation}{0}
\renewcommand{\theequation}{A.\arabic{equation}}
\renewcommand{\theHequation}{appendix.\arabic{equation}}
\appendix
\renewcommand{\thesection}{\Alph{section}}
\renewcommand{\thesubsection}{\thesection.\arabic{subsection}}
\renewcommand{\thefigure}{\thesection.\arabic{figure}}
\renewcommand{\thetable}{\thesection.\arabic{table}}

\setcounter{figure}{0}
\setcounter{table}{0}

\section{Appendix}

\subsection{Additional method specifications}
\label{subsec: lossweight_supmat}

Table~\ref{tab:implementation-details} summarizes additional architecture and training settings used for HOIster.
The DINOv3 backbone is fully frozen throughout HOI training. We precompute text embeddings with DINO.txt using the prompts ``a photo of a/an [object]'' and ``a person [verb]'', with verbs in their \emph{-ing} form.

\begin{table}[b]
\centering
\caption{Architecture and training configuration used for HOIster.}
\label{tab:implementation-details}
\small
\setlength{\tabcolsep}{5pt}
\begin{tabular}{lc}
\toprule
Parameter & Value \\
\midrule
Interaction queries per person ($Q$) & 15 \\
HOI decoder layers & 3 \\
Input image resolution & $448\times448$ \\
Training batch size & 60 \\
\bottomrule
\end{tabular}
\end{table}

\subsubsection{Target-mask generation}
\label{subsec:target-mask-generation}

Target masks are generated once, before training, using SAM2.1 Hiera-L~\cite{sam2}. 
We encode each image once and prompt SAM2 separately for every annotated instance using only its ground-truth box. 
We retain the resulting binary mask and apply $3\times3$ morphological closing and hole filling. 
During training, masks undergo the same random crop and horizontal flip as their images and boxes. Each binary mask is then converted to the $64\times64$ decoder target by combining a nearest-neighbour resize, which defines its strict support, with a bilinearly resized version smoothed by a $7\times7$ Gaussian kernel ($\sigma=1.2$). 
We multiply the smoothed map by the hard support to prevent leakage beyond the mask and normalise its maximum to one. 
SAM2 is thus used only for offline supervision generation and is not required during model optimisation or inference.

\subsubsection{Mask loss details}
\label{subsec: dice_supmat}

As described in Sec.~\ref{subsec:target_discovery} of the main paper, HOIster predicts a parameter-free target mask for each interaction query and supervises it with our proposed recall--exclusion localisation loss. In Tab.~\ref{tab:mask-ablation} of the main paper, we ablate this loss against a standard Dice loss. For comparison, we replace our loss with

\begin{equation}
\mathcal{L}_{\mathrm{Dice}}
=
1 -
\frac{2 \| \sigma(S) \odot M_{\mathrm{gt}} \|_1}
{\|\sigma(S)\|_1 + \|M_{\mathrm{gt}}\|_1},
\end{equation}

where $\sigma(S)$ is the predicted mask probability map and $M_{\mathrm{gt}}$ is the target mask. Dice optimises global foreground overlap and penalises excess activation only through its normalisation term; other plausible object instances are not treated as structured negatives. Our recall--exclusion loss instead decomposes localisation into target coverage and distractor suppression. Its exclusion term explicitly uses other object masks as instance-level negatives, encouraging more selective query-to-object assignment in cluttered scenes.

\subsection{Dataset analysis}

\subsubsection{Cross-dataset taxonomy overlap}
\label{subsec:taxonomy-overlap}

Our cross-dataset evaluations use SWIG-HOI as the source dataset and HICO-DET or V-COCO as the target. 
We define a target interaction as \emph{seen} when its action predicate has a directly supervised counterpart in the SWIG-HOI training taxonomy. We construct the correspondence by normalising inflection (e.g., \texttt{carry}$\rightarrow$\texttt{carrying}) and dataset-specific relational suffixes (e.g., \texttt{sit\_on}$\rightarrow$\texttt{sitting} and \texttt{drink\_with}$\rightarrow$\texttt{drinking}). 
We deliberately do not merge merely related predicates: for example, \texttt{hold} is not equated with \texttt{carry}, and \texttt{look} is not equated with \texttt{stare} or \texttt{examine}.

\paragraph{SWIG-HOI to HICO-DET.}
HICO-DET contains 117 predicates, one of which is \texttt{no\_interaction}. We exclude this background relation when measuring semantic overlap. Of the remaining 116 predicates, 74 (63.8\%) are represented in SWIG-HOI and 42 (36.2\%) are unseen. Because HICO-DET HOI classes are verb--object pairs, these predicates induce 321 seen and 199 unseen classes among its 520 foreground interactions, corresponding to 61.7\% and 38.3\%, respectively. The 80 \texttt{no\_interaction} classes are reported only as part of full HICO-DET mAP. Table~\ref{tab:hico-swig-overlap} gives the complete predicate split used for the results in the main paper.

\begin{table*}[t]
\centering
\caption{Complete HICO-DET predicate split with respect to SWIG-HOI supervision. Relational suffixes are retained here to show the original HICO-DET labels. The \texttt{no\_interaction} predicate is excluded.}
\label{tab:hico-swig-overlap}
\small
\setlength{\tabcolsep}{6pt}
\begin{tabular}{p{0.58\textwidth}p{0.36\textwidth}}
\toprule
\textbf{Seen in SWIG-HOI (74)} & \textbf{Unseen in SWIG-HOI (42)} \\
\midrule
\texttt{adjust}, \texttt{assemble}, \texttt{block}, \texttt{board}, \texttt{break}, \texttt{brush\_with}, \texttt{buy}, \texttt{carry}, \texttt{catch}, \texttt{chase}, \texttt{check}, \texttt{clean}, \texttt{cook}, \texttt{drag}, \texttt{drink\_with}, \texttt{drive}, \texttt{dry}, \texttt{eat}, \texttt{eat\_at}, \texttt{feed}, \texttt{fill}, \texttt{flip}, \texttt{grind}, \texttt{hit}, \texttt{hug}, \texttt{hunt}, \texttt{install}, \texttt{jump}, \texttt{kick}, \texttt{kiss}, \texttt{launch}, \texttt{lick}, \texttt{lift}, \texttt{light}, \texttt{load}, \texttt{make}, \texttt{milk}, \texttt{open}, \texttt{operate}, \texttt{pack}, \texttt{paint}, \texttt{pay}, \texttt{peel}, \texttt{pick}, \texttt{pick\_up}, \texttt{pour}, \texttt{pull}, \texttt{push}, \texttt{read}, \texttt{release}, \texttt{repair}, \texttt{ride}, \texttt{row}, \texttt{scratch}, \texttt{serve}, \texttt{shear}, \texttt{sign}, \texttt{sit\_at}, \texttt{sit\_on}, \texttt{slide}, \texttt{smell}, \texttt{spin}, \texttt{squeeze}, \texttt{stir}, \texttt{swing}, \texttt{talk\_on}, \texttt{teach}, \texttt{throw}, \texttt{tie}, \texttt{train}, \texttt{turn}, \texttt{type\_on}, \texttt{wash}, \texttt{wave}
&
\texttt{blow}, \texttt{control}, \texttt{cut}, \texttt{cut\_with}, \texttt{direct}, \texttt{dribble}, \texttt{exit}, \texttt{flush}, \texttt{fly}, \texttt{greet}, \texttt{groom}, \texttt{herd}, \texttt{hold}, \texttt{hop\_on}, \texttt{hose}, \texttt{inspect}, \texttt{lasso}, \texttt{lie\_on}, \texttt{lose}, \texttt{move}, \texttt{park}, \texttt{pet}, \texttt{point}, \texttt{race}, \texttt{run}, \texttt{sail}, \texttt{set}, \texttt{sip}, \texttt{stab}, \texttt{stand\_on}, \texttt{stand\_under}, \texttt{stick}, \texttt{stop\_at}, \texttt{straddle}, \texttt{tag}, \texttt{text\_on}, \texttt{toast}, \texttt{walk}, \texttt{watch}, \texttt{wear}, \texttt{wield}, \texttt{zip}
\\
\bottomrule
\end{tabular}
\end{table*}

\paragraph{SWIG-HOI to V-COCO.}
Under the same rule, 14 of V-COCO's 26 actions (53.8\%) are seen in SWIG-HOI and 12 (46.2\%) are unseen (Table~\ref{tab:vcoco-swig-overlap}). 
When a V-COCO label names both an action and its target, we compare only the underlying action. Thus, \texttt{talk\_on\_phone} is counted as seen because SWIG-HOI contains \texttt{talking}, and \texttt{work\_on\_computer} is seen because SWIG-HOI contains \texttt{working}. 
V-COCO additionally distinguishes agent and target roles. The action split therefore yields 30 seen and 21 unseen categories among the 51 action--role outputs used by our model. 
Considering only the 25 categories with a localised target role, 16 are seen and 9 are unseen.

For HICO-DET, we report separate SWIG-seen and SWIG-unseen results alongside full mAP. 
For V-COCO, we follow the standard protocol and evaluate all categories together rather than reporting a seen/unseen split. 
Although 12 of the 26 action categories (46.2\%) are unseen, they account for 70.6\% of positive agent--action annotations and 57.9\% of positive target-role instances in the official V-COCO test set.

\begin{table}[t]
\centering
\caption{Complete V-COCO action split with respect to SWIG-HOI supervision.}
\label{tab:vcoco-swig-overlap}
\small
\setlength{\tabcolsep}{4pt}
\begin{tabular}{p{0.47\columnwidth}p{0.47\columnwidth}}
\toprule
\textbf{Seen (14)} & \textbf{Unseen (12)} \\
\midrule
\texttt{carry}, \texttt{catch}, \texttt{drink}, \texttt{eat}, \texttt{hit}, \texttt{jump}, \texttt{kick}, \texttt{read}, \texttt{ride}, \texttt{sit}, \texttt{surf}, \texttt{talk\_on\_phone}, \texttt{throw},
\texttt{work\_on\_computer}
&
\texttt{cut}, \texttt{hold}, \texttt{lay}, \texttt{look}, \texttt{point}, \texttt{run}, \texttt{ski}, \texttt{skateboard}, \texttt{smile}, \texttt{snowboard}, \texttt{stand}, \texttt{walk}
\\
\bottomrule
\end{tabular}
\end{table}

\setcounter{figure}{2}
\begin{figure*}[t]
    \centering
    \begin{minipage}[t]{0.24\textwidth}
        \centering
        \includegraphics[height=2.35cm,keepaspectratio]{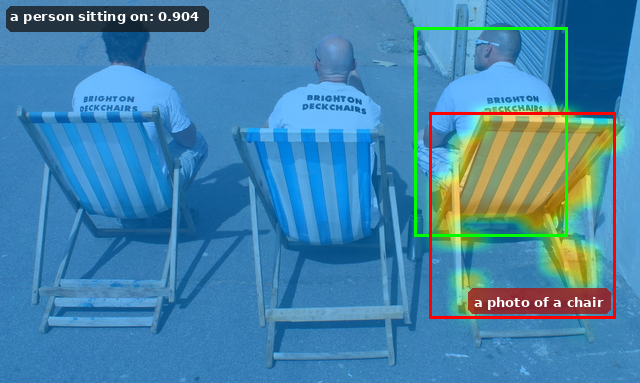}\par
        {\small (a) HICO-DET image}
    \end{minipage}
    \hfill
    \begin{minipage}[t]{0.24\textwidth}
        \centering
        \includegraphics[height=2.35cm,keepaspectratio]{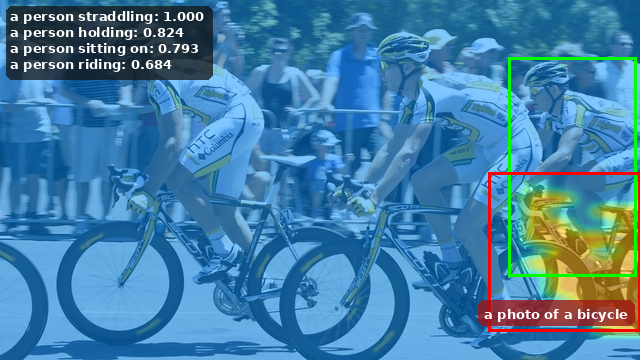}\par
        {\small (b) HICO-DET image}
    \end{minipage}
    \hfill
    \begin{minipage}[t]{0.24\textwidth}
        \centering
        \includegraphics[height=2.35cm,keepaspectratio]{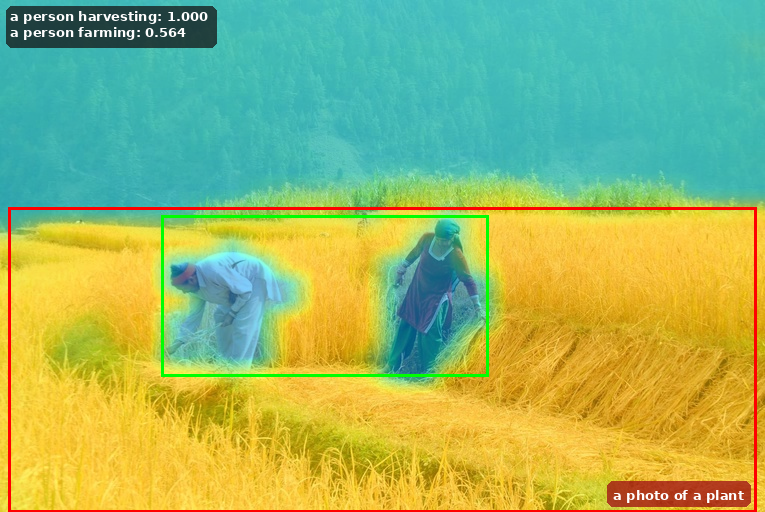}\par
        {\small (c) SWIG-HOI image}
    \end{minipage}
    \hfill
    \begin{minipage}[t]{0.24\textwidth}
        \centering
        \includegraphics[height=2.35cm,keepaspectratio]{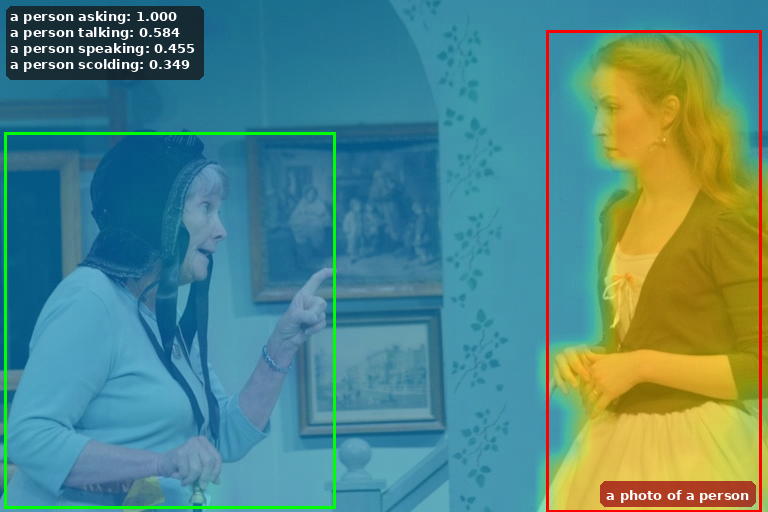}\par
        {\small (d) SWIG-HOI image}
    \end{minipage}
    \caption{Qualitative predictions with the fully-trained model.}
    \label{fig:qualitative}
\end{figure*}
\setcounter{figure}{0}

\subsubsection{Person-annotation mismatch analysis}
\label{subsec:person-annotation-mismatch}

We further analyse the person-box disagreement reported in Tab.~\ref{tab:person-box-statistics} of the main paper. To reduce detector-specific errors, we retain only people detected by both YOLOv10-X and RT-DETR-R101 with confidence at least $0.5$ and mutual IoU $\geq0.5$. We refer to these as \emph{detector-consensus people} and compare them with the person annotations in SWIG-HOI and HICO-DET.

We identify three recurring annotation discrepancies. An \emph{unannotated visible person} is detected by both models but is not covered by any dataset annotation. A \emph{group/coarse subject box} represents several people, or a broad action region, with one annotation. A \emph{repeated subject box} occurs when the same physical person is stored several times. These patterns concern which people the datasets represent and how they represent them, rather than box localisation alone.

\begin{figure*}[p]
    \centering
    \includegraphics[width=\textwidth,height=0.84\textheight,keepaspectratio]{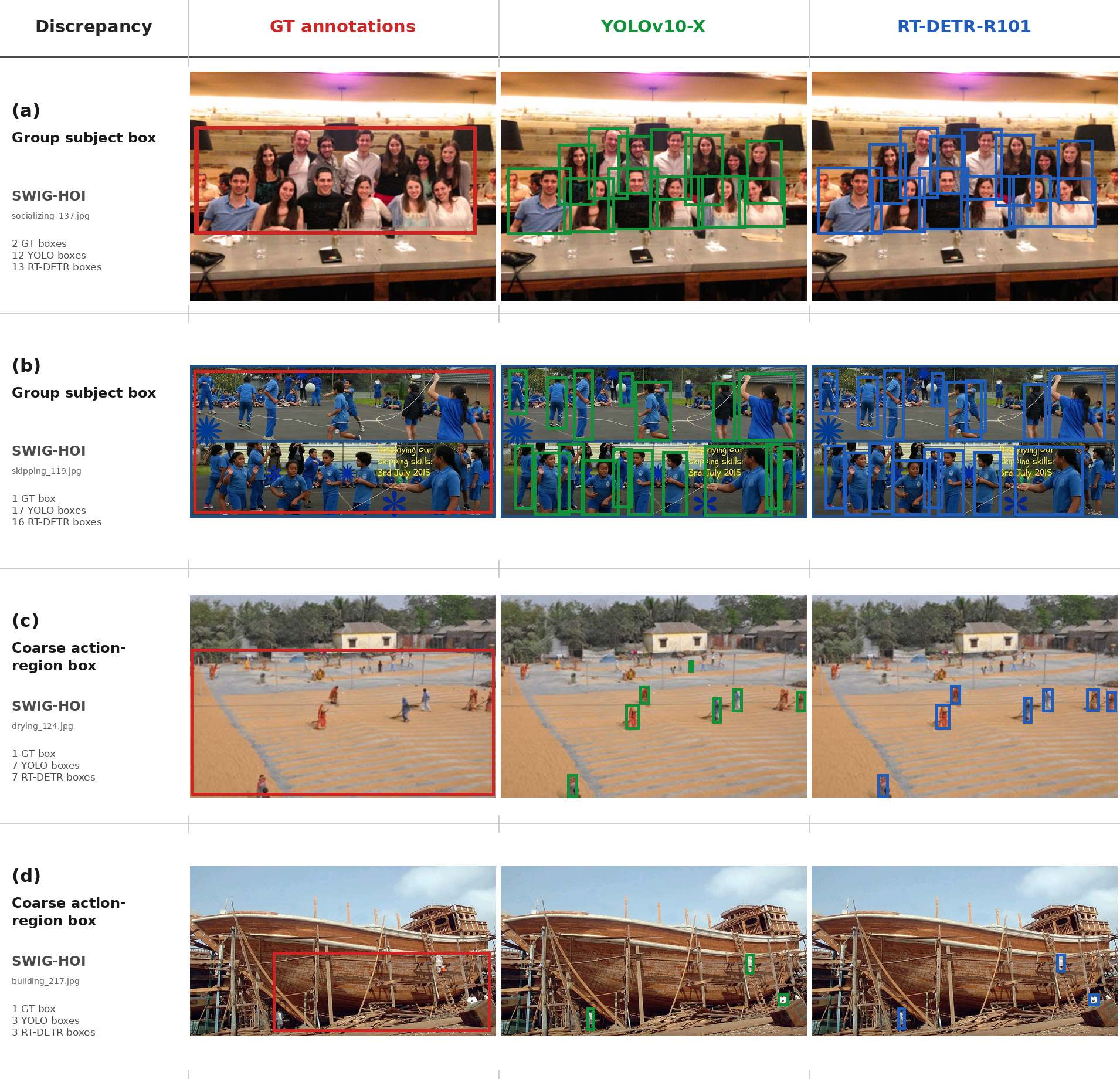}
    \caption{Representative SWIG-HOI person-annotation discrepancies. Columns show the discrepancy, dataset annotations, YOLOv10-X detections, and RT-DETR-R101 detections; both detectors use confidence $\geq0.5$. SWIG-HOI groups multiple people into one box.}
    \label{fig:swig-person-annotation-mismatches}
\end{figure*}

\begin{figure*}[p]
    \centering
    \includegraphics[width=\textwidth,height=0.84\textheight,keepaspectratio]{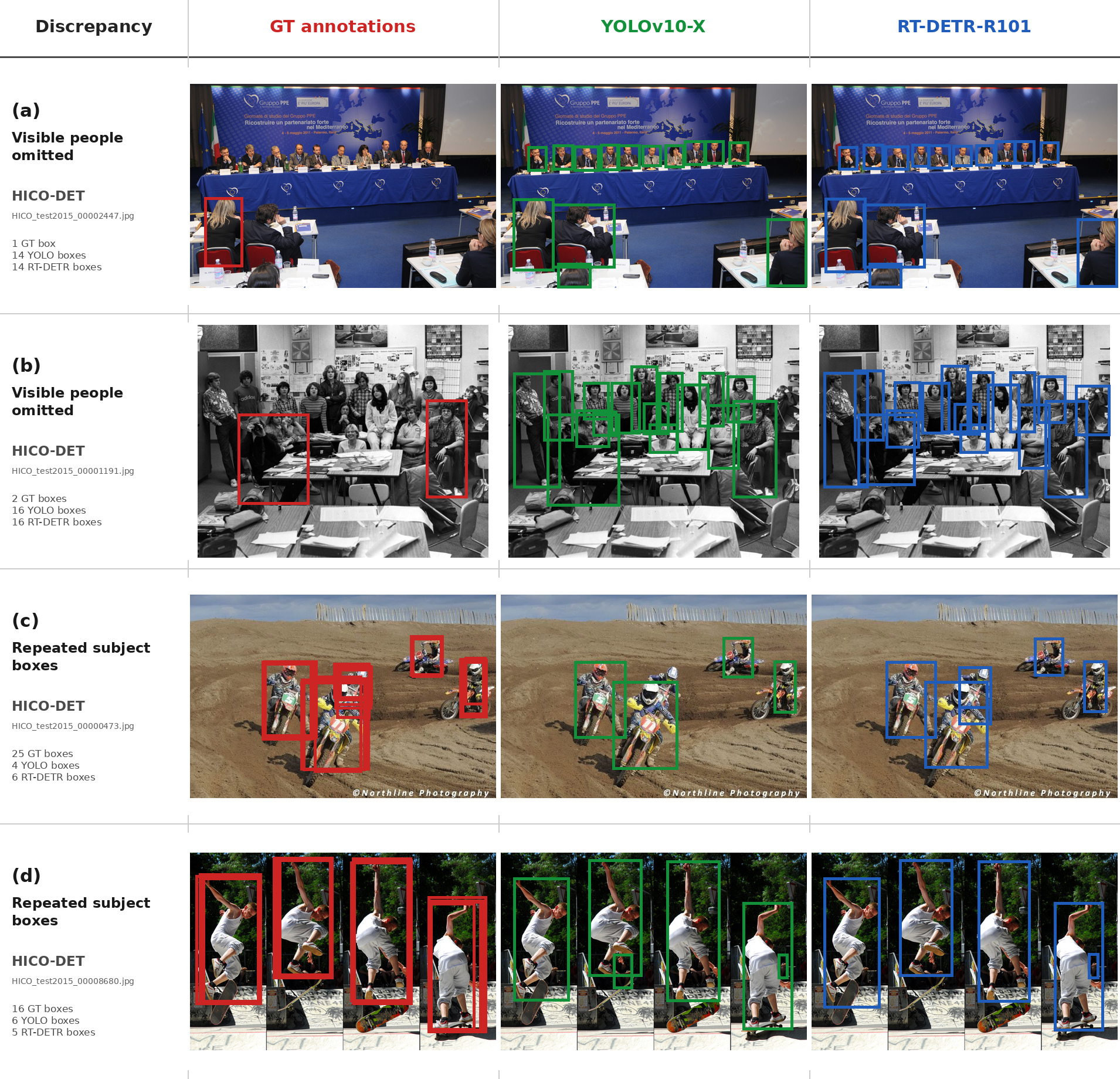}
    \caption{Representative HICO-DET person-annotation discrepancies, using the same column layout and confidence threshold as Fig.~\ref{fig:swig-person-annotation-mismatches}. HICO-DET omits visible people outside its selected interactions (a--b) and repeats boxes for the same physical subject across relation annotations (c--d). YOLOv10-X and RT-DETR-R101 independently recover closely corresponding person instances.}
    \label{fig:hico-person-annotation-mismatches}
\end{figure*}

\paragraph{Unannotated visible people.}
A person can have low IoU with a group annotation even when the annotation contains that person. We therefore use coverage: a detector-consensus person is considered unannotated only if every dataset box contains less than 50\% of its area. By this definition, 5,393 of 26,759 SWIG-HOI consensus people (20.2\%) are unannotated, across 2,449 of 13,588 images (18.0\%). In HICO-DET, this rises to 8,119 of 23,798 people (34.1\%) across 3,063 of 9,546 images (32.1\%). The examples show visible bystanders or background people in both datasets (Fig.~\ref{fig:swig-person-annotation-mismatches}d and Fig.~\ref{fig:hico-person-annotation-mismatches}a--b). The higher frequency in HICO-DET is consistent with interaction-centric annotation, which labels selected HOI subjects rather than every visible person.

\paragraph{Group/coarse subject boxes in SWIG-HOI.}
We classify an annotation as a group box when it contains at least 80\% of each of two or more spatially distinct detector-consensus people. This occurs for 2,464 SWIG-HOI annotations across 2,309 images (17.0\% of the dataset), compared with 1,087 annotations across 739 HICO-DET images (7.7\%). We separately identify coarse boxes whose area is at least twice that of an enclosed consensus person and whose IoU with that person is below $0.45$. We find 1,463 such boxes in SWIG-HOI and 494 in HICO-DET. Figure~\ref{fig:swig-person-annotation-mismatches} shows both cases: a dataset box may represent an entire group or action region, while a conventional detector returns one box per person.

\paragraph{Repeated HICO-DET subject boxes.}
HICO-DET stores a subject box with each HOI relation. The same person can therefore appear several times with identical or slightly different boxes. Annotation-level NMS at IoU $\geq0.95$ reduces the HICO-DET test annotations from 30,896 to 28,473 boxes, a reduction of 7.8\%; the corresponding reduction for SWIG-HOI is 1.5\%. Table~\ref{tab:person-box-statistics-deduplicated} reports the agreement statistics after this conservative deduplication, while Tab.~\ref{tab:person-box-statistics} of the main paper retains the original annotations. Figure~\ref{fig:hico-person-annotation-mismatches}(c--d) illustrates how many relation-level boxes can refer to fewer physical people. This is not necessarily a labelling error, but it differs from the one-box-per-person output of a conventional detector.

\begin{table}[!t]
\centering
\caption{Pairwise person-box agreement after annotation-level NMS at IoU $\geq0.95$ on HICO-DET. SWIG-HOI and detector-to-detector rows are repeated for context. Detection confidence and matching IoU are $\geq0.5$; median IoU uses matched pairs.}
\label{tab:person-box-statistics-deduplicated}
\small
\setlength{\tabcolsep}{3pt}
\begin{tabular}{lccc}
\toprule
Comparison & Matched $A/B$ & F1 & Med. IoU \\
\midrule
\multicolumn{4}{l}{\textbf{SWIG-HOI}} \\
Ann. $\leftrightarrow$ YOLO & 77.4/46.6 & 58.2 & 0.961 \\
Ann. $\leftrightarrow$ RT-DETR & 78.0/43.0 & 55.4 & 0.955 \\
YOLO $\leftrightarrow$ RT-DETR & \textbf{93.0/85.0} & \textbf{88.8} & \textbf{0.967} \\
\midrule
\multicolumn{4}{l}{\textbf{HICO-DET}} \\
Ann. $\leftrightarrow$ YOLO & 49.2/56.2 & 52.4 & 0.911 \\
Ann. $\leftrightarrow$ RT-DETR & 51.5/49.8 & 50.6 & 0.898 \\
YOLO $\leftrightarrow$ RT-DETR & \textbf{95.4/80.8} & \textbf{87.5} & \textbf{0.962} \\
\bottomrule
\end{tabular}
\end{table}
\FloatBarrier

Overall, the mismatch is mainly caused by omitted people, group annotations, and repeated relation-level boxes. This explains why the two independent detectors agree strongly with each other but less with the benchmark annotations, and motivates keeping person localisation replaceable in HOIster.

\subsection{Additional evaluations}
\label{subsec:additional-evaluations}

\subsubsection{In-domain HICO-DET evaluation}
\label{subsec:hico-indomain}

Table~\ref{tab:hico-indomain} complements the cross-dataset experiments with in-domain training on HICO-DET under the standard rare-first split. 
We evaluate the best HICO-DET checkpoint using DEIMv2 fine-tuned on HICO-DET person annotations. 
For direct comparison with prior work, the reported mAP includes all 600 HICO-DET interaction categories, and we compare only open-vocabulary methods that do not rely on a pre-trained object detector.

\begin{table}[t]
\centering
\caption{HICO-DET results for open-vocabulary methods without a pre-trained object detector under the rare-first split (mAP \%). Best results are bold and second-best results are underlined.}
\label{tab:hico-indomain}
\small
\setlength{\tabcolsep}{2.5pt}
\begin{tabular}{lccc}
\toprule
Method & Unseen & Seen & Full \\
\midrule
THID~\cite{THID} & 15.53 & 24.32 & 22.96 \\
CMD-SE~\cite{CMD-SE} & 16.70 & 23.95 & 22.35 \\
SGC-Net~\cite{SGCNet} & 23.27 & 28.34 & 27.22 \\
INP-CC~\cite{INP-CC} & 17.38 & 24.74 & 23.12 \\
SL-HOI~\cite{slhoi2026} & \textbf{40.53} & \textbf{42.99} & \textbf{42.49} \\
\midrule
HOIster (ours) & \underline{33.12} & \underline{35.75} & \underline{35.22} \\
\bottomrule
\end{tabular}
\end{table}

HICO-DET's limited interaction vocabulary makes its object--verb compatibility particularly informative. 
Atomic interaction classifiers such as SL-HOI can exploit this object bias because recognizing the object sharply narrows the possible triplets. 
For example, the object \emph{toaster} is compatible only with \emph{hold}, \emph{operate} and \emph{repair}; identifying the object therefore places the ground-truth interaction within a very small candidate set. In contrast, SWIG-HOI requires generalization over a much larger interaction vocabulary, where memorizing compatible triplets is less effective. In this setting, HOIster's factorised predictions can recombine verb and object knowledge, yielding stronger full, rare, and unseen results in Tab.~\ref{tab:swig-sota} of the main paper.

\subsubsection{Qualitative predictions}
Fig.~\ref{fig:qualitative} provides qualitative examples from HOIster.
In figure (a), the model correctly associates the person with the relevant chair despite the presence of multiple similar objects in the scene.
In occluded and crowded scenes, as in figure (b), the mask provides finer spatial evidence than the box alone and helps disambiguate the partially occluded target object. 
On SWIG-HOI, figure(c) illustrates that the model can handle interactions involving multiple people and produce coherent masks for large target regions. 
Finally, (d) shows that the person-centric formulation naturally extends to human--human interactions, where the target object is another person.

\end{document}